\documentclass[sigconf]{acmart}

\AtBeginDocument{}
\usepackage{enumitem}   
\newcommand{\utokyo}{\affiliation{%
  \institution{The University of Tokyo}\city{Tokyo}\country{Japan}}}

\graphicspath{{figures/}{./}}

\copyrightyear{2026}
\acmYear{2026}
\setcopyright{cc}
\setcctype{by}
\acmConference[SIGSPATIAL '26]{The 34th ACM International Conference on
  Advances in Geographic Information Systems}{November 03--06,
  2026}{Riverside, CA, USA}
\acmBooktitle{The 34th ACM International Conference on Advances in Geographic Information Systems (SIGSPATIAL '26), November 03--06, 2026, Riverside, CA, USA}
\acmDOI{10.1145/3841645.3843333}
\acmISBN{979-8-4007-2950-8/2026/11}

\begin{document}

\title[Congestion Forecasting (Actionably) Revisited]{Congestion
Forecasting (Actionably) Revisited: Limitations of
Deep Learning and Potential of LLM-as-Data-Scientist}

\author{Dizhi Huang}
\email{dizhi.huang@koshizuka-lab.org}
\utokyo
\author{Lifeng Lin}
\email{lifeng.lin@koshizuka-lab.org}
\utokyo
\author{Kazuma Hatano}
\email{kazuma.hatano@koshizuka-lab.org}
\utokyo
\author{Noboru Koshizuka}
\email{noboru@koshizuka-lab.org}
\utokyo
\author{Hangli Ge}
\email{hangli.ge@koshizuka-lab.org}
\utokyo
\renewcommand{\shortauthors}{Huang et al.}

\begin{abstract}
Mainstream deep learning for traffic forecasting assumes recent observations
are available at inference time. Yet operators must announce holiday congestion
weeks ahead, when no recent observation of the target period exists. We therefore
ask whether this observation-dependent setup is actually \emph{actionable}. Working
with professional analysts at a Japanese expressway operator, we find
long-horizon forecasting is geometric and calendar-driven: each past congestion
event is summarized as a triangle on the time--space plane, and a few
calendar-analogous past years are overlaid. Guided by this, we build a
deliberately simple, tuning-free system in which a large language model
reproduces this workflow under explicit geometric constraints. On Golden Week
and Obon data from two expressways, it reaches a mean grid F1 of 0.56, on par
with the human analyst and, on average, ahead of trained deep-learning
baselines, which surpass it only on the densest, most periodic corridor. A
faithful rendering of the analyst's reasoning thus matches both human and
learned forecasters in the setting operations care about most, making the case
for rethinking congestion forecasting around what makes a forecast actionable,
not merely accurate.
\end{abstract}



\maketitle

\section{Introduction}
Traffic congestion on expressway networks causes substantial economic loss,
excess fuel and emissions, and degraded travel reliability. In Japan, congestion
during national holidays such as Golden Week and Obon routinely produces queues
of tens of kilometers and delays of several hours; the longest single congestion
on record reached 113.2~km on the Tohoku Expressway~\cite{nexco_forecaster}.
Accurate forecasts of the spatiotemporal extent of this congestion let operators
issue advisories and travelers adjust plans in advance.

Data-driven forecasting has progressed from statistical models through machine
learning to deep architectures, but the dominant paradigm assumes that
\emph{recent} traffic observations are available at inference time to condition
the forecast. This assumption breaks down for holiday congestion: advisories must
be issued weeks or months ahead, when no recent observation of the target period
exists, and accuracy is in any case known to degrade as the horizon
lengthens~\cite{b3}. Recent work pushes models toward longer horizons:
Informer~\cite{informer}, XXLTraffic~\cite{xxltraffic}, and 30-day traffic
forecasting~\cite{zheng2025}; CausalGRIT~\cite{causalgrit} reframes congestion as
causal graph reasoning. All of these, however, still condition on a recent
observation window, leaving long-horizon, \emph{observation-free} forecasting
largely outside their scope. Others augment this window with auxiliary demand
signals such as online route-search logs to reach next-day or next-week
horizons~\cite{kosugi2022,matsunaga2023,frtp}, but still presume a recent window
the long-horizon holiday setting does not provide. A parallel line casts large language models (LLMs)
as analysts over structured and spatial data~\cite{geopandasai} and adapts them
to spatio-temporal traffic~\cite{urbangpt,stllm,promptmining}; but there the LLM
consumes recent observations and, where present, is not itself the predictor, and
geometric reasoning remains a known LLM weakness~\cite{b21,b22}.

Over roughly two years of collaboration with professional analysts at a Japanese
expressway operator, we found the task is carried out with \emph{no} recent
observations. Analysts match the target holiday to calendar-analogous past years,
abstract each past congestion event as a triangle on the time--space plane, and
overlay these triangles to anticipate the coming holiday. We ask whether a simple
system can reproduce this reasoning, and use it to revisit how long-horizon
congestion forecasting should be approached. Our contributions are:

\begin{itemize}[leftmargin=1.2em,topsep=2pt,itemsep=1pt]
    \item \textbf{A formative study} of how long-horizon holiday forecasting is
    actually done, revealing a geometric, calendar-driven rather than
    observation-driven workflow, and the operational criteria that make a
    forecast actionable (Section~\ref{sec:method}).
    \item \textbf{A tuning-free instantiation} in which an LLM reproduces this
    workflow: it consolidates the congestion geometry of calendar-analogous
    years (used as provided by the analysts, and reproducible by a simple
    weekday--holiday matching rule) under explicit geometric constraints
    (Section~\ref{sec:method}).
    \item \textbf{An empirical validation} on two expressways across two holiday
    seasons, where the system approaches the human analyst and, on average,
    outperforms deep-learning baselines run in this observation-free regime
    (Section~\ref{sec:eval}).
\end{itemize}

\section{The Analyst Workflow and Our Method}
\label{sec:method}

\subsection{Formative Study: How Forecasting Is Done}
This work draws on an ongoing collaboration with NEXCO East Japan, the operator
of the expressways we study. Over approximately two years we held monthly
meetings with four to five staff of the operator's Traffic Technology Division,
including its department head, section chief, and two professional traffic
analysts, combining the analysts' own account of their workflow, joint review of
historical congestion records and published forecast maps, and the operator's
internal forecasting-system and congestion-statistics documentation. Two features
of the workflow shaped this paper.

\textbf{Forecasts are issued far ahead, without recent observations.} NEXCO
publishes holiday congestion forecasts well before the holiday, as congestion
maps organized by date and direction~\cite{nexco_forecaster,nexco_guide}. At that
horizon no recent measurement of the target period exists; the analysts neither
have nor use near-term observations.

\begin{figure}[tb]
\centering
\includegraphics[width=0.95\columnwidth]{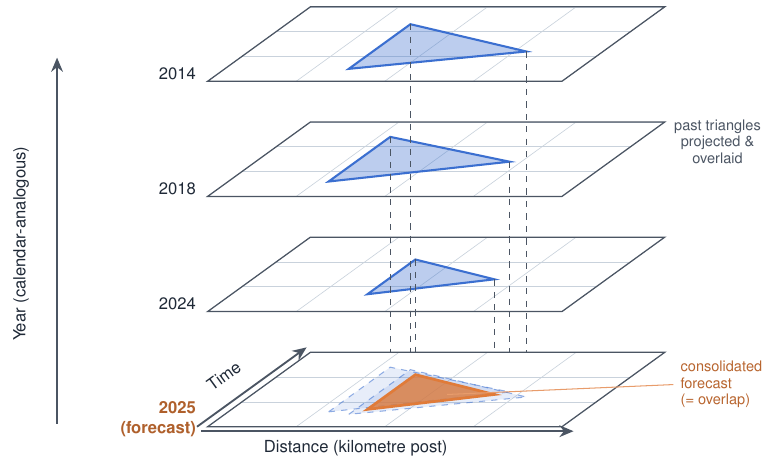}
\caption{The analyst's overlay method. Congestion from a few calendar-analogous
past years is abstracted as triangles on the time--space plane and overlaid to
anticipate the coming holiday---a geometric, observation-free procedure we
instantiate with an LLM.}
\label{fig:overlay}
\end{figure}

\textbf{The method is geometric and calendar-analogous.} In place of recent data,
analysts summarize each past congestion event by its onset, peak, and clearing
times and its maximum queue length (effectively a triangle on the time--space
plane) and overlay the triangles from a few past years
(Fig.~\ref{fig:overlay}). The years are not the most recent ones: drawing on
experience, they select only the few prior years whose calendar layout, traffic
level, and network configuration most resemble the target, since the same holiday
lands on different weekdays in different years, producing different runs of
consecutive days off and hence different demand. Finally, the operator issues and
assesses forecasts only for \emph{major} congestion (queues of roughly
$\ge10$~km), since it is major congestion that drives traveler decisions.

\subsection{Instantiating the Workflow with an LLM}
\begin{figure}[tb]
\centering
\includegraphics[width=\columnwidth]{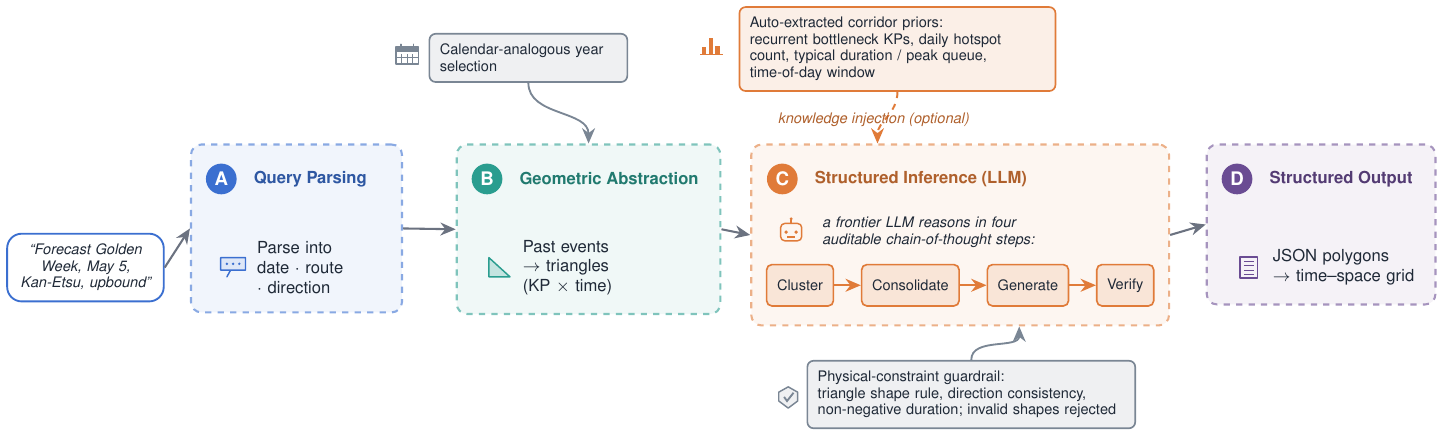}
\caption{The tuning-free pipeline. A query is parsed, calendar-analogous events
are abstracted into triangles, and an LLM reasons over them in four auditable
steps (cluster, consolidate, generate, verify) bounded by a physical-constraint
guardrail; results are emitted as congestion polygons on the time--space grid.}
\label{fig:pipeline}
\end{figure}

Our method is a faithful, tuning-free instantiation of this workflow: abstract
each past event as a triangle, select calendar-analogous years so no recent
observations are needed, and let an LLM play the analyst's consolidation role
through an auditable reasoning trace (Fig.~\ref{fig:pipeline}).

\textbf{Problem.} A query $(d,r,\delta)$ gives a target date, expressway, and
travel direction. Available information is the calendar structure of the target
period (known months ahead) and historical congestion records from a small set of
calendar-analogous reference years, each event recorded as bottleneck
kilometer-post, onset/peak/end times, and maximum queue length. The output is a
set of predicted congestion polygons on the time--space plane, directly
visualizable and carrying the operator's own attributes.

\textbf{Geometric abstraction.} A bottleneck congestion event occupies an
approximately triangular region on a time--space diagram: a vertical edge at the
fixed bottleneck, a slanted edge as the queue grows upstream and recovers, and a
temporal extent from onset to clearing. This structure has long been studied in
traffic-flow theory~\cite{b6}. Each event $e=(kp_{\text{start}}, t_{\text{start}},
t_{\text{peak}}, t_{\text{end}}, L_{\text{peak}})$ is deterministically mapped to a
triangular polygon $P=\{v_1,v_2,v_3\}$:
\begin{align}
    v_1 &= (kp_\text{start},\ t_\text{start}), &
    v_2 &= (kp_\text{start} + L_\text{peak},\ t_\text{peak}), \nonumber\\
    v_3 &= (kp_\text{start},\ t_\text{end}), && \label{eq:tri}
\end{align}
the vertical edge at the fixed bottleneck and the slanted edges capturing upstream
queue growth and recovery (for downbound traffic, $+L_\text{peak}$ denotes upstream
extent under a direction-normalized convention).

\textbf{Calendar-based case selection.} Reference cases are chosen by structural
calendar similarity rather than temporal proximity (e.g., predicting 2025 Golden
Week uses 2014, 2018, and 2024). This is the analysts' own rule; in our
experiments we use the years the analysts provide, and the same selection can be
reproduced automatically by a weekday--holiday matching rule.

\textbf{LLM inference.} A lightweight model parses the query; historical records
are abstracted into triangles; then a capable LLM operates on the polygons in
four auditable chain-of-thought~\cite{cot} steps: (i)~\emph{cluster} historical polygons by
spatiotemporal proximity into recurrent hotspots, (ii)~\emph{consolidate} each
cluster into a spatiotemporal envelope, (iii)~\emph{generate} one predicted
triangle per cluster, and (iv)~\emph{verify} it against geometric constraints
(direction consistency, non-negative duration, valid topology), rejecting
violations as a guardrail. The prompt is optionally augmented with per-corridor
priors (recurrent bottlenecks, typical duration, queue length, and time-of-day
window) extracted from the same historical records by a short script.
Predictions are emitted as JSON polygons. The pipeline uses GPT-5 for inference
and GPT-4o-mini for parsing, both at temperature~0 with enforced JSON schemas.

\section{Evaluation}
\label{sec:eval}
All experiments run in the actionable setting: forecasts are produced far ahead,
with no recent observations. We evaluate on congestion records from the Kan-Etsu
and Tohoku Expressways across Golden Week (GW) and Obon, in both directions
(\emph{four corridor--holiday settings}); the 2025 season is held out, and
calendar-analogous prior years provide the reference cases. We compare against
\emph{six} deep-learning models spanning recurrent (LSTM~\cite{lstm}), graph
(GAT~\cite{gat}, DCRNN~\cite{dcrnn}, Graph WaveNet~\cite{gwn}), and attention
(Transformer~\cite{transformer}, STAEformer~\cite{staeformer})
families, all trained on a decade (2014--2023) under the \emph{same}
observation-free constraint: only historical congestion grids at inference, no
recent observations or lag features. NEXCO's \emph{human analyst} is our human
reference. Every prediction is rasterized onto the road-structure KP grid and
scored by a single shared evaluator; we report micro-pooled grid F1. Sweeping
each deep-learning model's decision threshold leaves the ordering unchanged. All reference years
and few-shot examples are drawn from seasons on or before the training cut-off; no
information from the held-out 2025 period enters parsing, retrieval, or inference.

\begin{figure}[tb]
\centering
\includegraphics[width=\columnwidth]{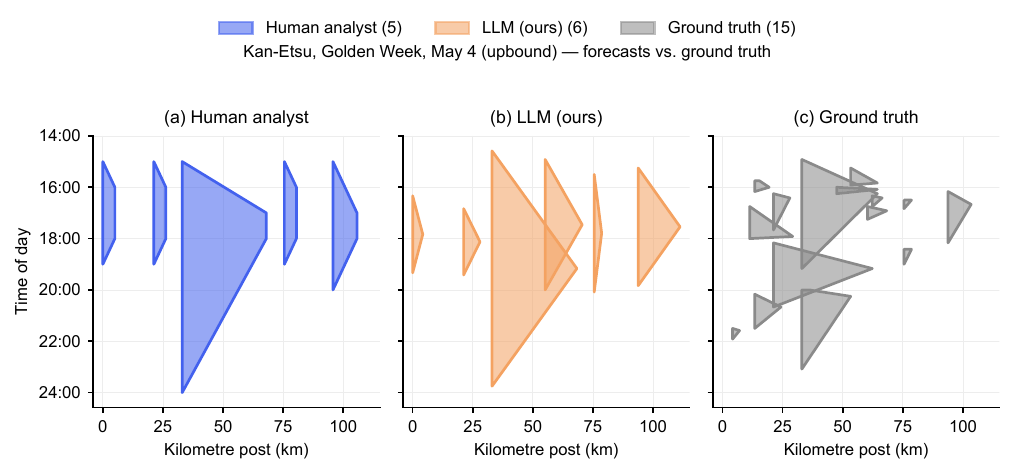}
\caption{Forecasts vs.\ ground truth (Kan-Etsu, Golden Week, May~4, upbound):
(a)~the human analyst's forecast, (b)~our system's forecast, (c)~the observed
congestion. Both place congestion at the same recurrent hotspots and align with
the ground truth.}
\label{fig:vs_analyst}
\end{figure}

\textbf{On par with the human analyst.} Averaged over the four settings the system
scores grid F1 0.564 against the analyst's 0.579 (Table~\ref{tab:main}); they
trade the lead per setting, with the gap never exceeding 0.05~F1, and a paired
bootstrap confirms it is not significant (mean difference $-0.015$, 95\% CI
$[-0.05,+0.02]$). Given the same reference congestion, analyst and system distil
it into a similar handful of forecast triangles placed on the same recurrent
bottlenecks (Fig.~\ref{fig:vs_analyst}). A tuning-free LLM thus recovers not
only the analyst's accuracy but the structure of its reasoning, with an auditable
trace.

\textbf{Ahead of deep-learning baselines.} The system has the highest mean grid F1
of any method and wins three of the four settings, ahead of every deep-learning
baseline on average (0.564 vs.\ 0.504 for the strongest, STAEformer, and 0.448 or
below for the other five; Table~\ref{tab:main}). The margin widens on the
\emph{actionable} metrics operators care about. On the 212 major ($\ge10$~km)
congestions across the four settings, the system covers them best at every
strictness: 72\% of major congestions overlapped by some predicted triangle at
region IoU$\ge0.1$ (95\% CI $[66,78]$) versus at most 43\% for any deep-learning
model, and 16.5\% versus $\le1.4\%$ at the strict IoU$\ge0.5$ (Table~\ref{tab:action}).
It achieves this while emitting only 233 predicted events, close to the 212 ground-truth ones, so coverage
is not bought by over-prediction: the deep-learning models instead spread a diffuse
probability field that yields few coherent, well-overlapping events.
It also recovers operational attributes most often, leading every deep-learning
model on all five: bottleneck within 5~km (30\% vs.\ $\le13\%$), peak time within
60~min (21\% vs.\ $\le10\%$), onset (16\% vs.\ $\le8\%$), queue length (16\% vs.\
$\le7\%$), and duration.

\begin{table}[tb]
\caption{Coverage of major ($\ge10$~km) congestion across all four
corridor--holiday settings (212 ground-truth major congestions): whole-triangle
hit rate: the fraction overlapped by some predicted triangle at region
IoU$\ge\tau$, the overlap test the analysts apply. $n_{\text{pred}}$ is the
method's total predicted events (precision context); the IoU$\ge$0.1 column gives
the 95\% bootstrap CI. Best per column in \textbf{bold}.}
\label{tab:action}
\centering
\resizebox{\columnwidth}{!}{%
\begin{tabular}{lcccc}
\toprule
\textbf{Method} & $n_{\text{pred}}$ & \textbf{IoU$\ge$0.1} & \textbf{IoU$\ge$0.3} & \textbf{IoU$\ge$0.5} \\
\midrule
\textbf{Proposed system} & 233 & \textbf{71.7}~[66,78] & \textbf{32.1} & \textbf{16.5} \\
Transformer              &  91 & 42.9~[36,50] & 7.5 & 1.4 \\
STAEformer               &  90 & 41.5~[35,49] & 8.0 & 1.4 \\
Graph WaveNet            &  50 & 30.7~[25,37] & 3.8 & 0.9 \\
GAT                      &  45 & 27.8~[22,34] & 3.3 & 0.0 \\
LSTM                     &  89 & 27.4~[22,33] & 6.1 & 0.9 \\
DCRNN                    &  48 & 23.1~[17,29] & 5.2 & 0.0 \\
\bottomrule
\end{tabular}}
\end{table}

\textbf{Where trained models win.} The informative exception is Obon Tohoku, where
several deep-learning models lead both the system and the analyst (Transformer
0.609, LSTM 0.566, STAEformer 0.556 vs.\ 0.466 and 0.468). That
corridor's congestion is dense and strongly periodic, so a model trained on ten
years of it reproduces the recurring pattern, and high-recall prediction is
rewarded when congestion is pervasive (recall 0.61--0.77). This marks the boundary of the observation-free approach: it is the
right tool where the target is sparse or novel and recent observations are
unavailable---the regime that dominates operational practice---whereas a long,
stationary observation history can favor a trained model.

\textbf{Ablation.} Replacing the LLM with a rule-based geometry-only pipeline
(same reference data and grid) drops mean grid F1 from 0.564 to 0.459, coverage
from 72\% to 50\%, and bottleneck accuracy from 30\% to 10\%, so the
calendar-semantic case selection and cross-year consolidation, not the geometry
alone, carry the result; swapping only the inference model, GPT-4o$\to$GPT-5
raises grid F1 from 0.49 to 0.56.

\begin{table}[tb]
\caption{Grid F1 across the four corridor--holiday settings (GW/Obon $\times$
Kan-Etsu (K)/Tohoku (T); shared evaluator, micro-pooled). The tuning-free system
is on par with the human analyst and exceeds every deep-learning model on average
and on three of four settings; on the dense, strongly-periodic Obon Tohoku
corridor trained models lead. Brackets give the 95\% bootstrap CI on the mean.
Best deep-learning entry per column underlined; overall best in \textbf{bold}.}
\label{tab:main}
\centering
\resizebox{\columnwidth}{!}{%
\begin{tabular}{llccccc}
\toprule
\textbf{Method} & \textbf{Family} & \textbf{GW-K} & \textbf{Ob-K} & \textbf{GW-T} & \textbf{Ob-T} & \textbf{Mean} \\
\midrule
Human analyst          & ---     & \textbf{0.651} & 0.541 & \textbf{0.656} & 0.468 & \textbf{0.579}~[.52,.61] \\
\textbf{Proposed}      & LLM     & 0.609 & \textbf{0.552} & 0.630 & 0.466 & 0.564~[.50,.59] \\
\midrule
STAEformer             & attn    & \underline{0.526} & \underline{0.390} & \underline{0.544} & 0.556 & \underline{0.504} \\
Transformer            & attn    & 0.367 & 0.302 & 0.513 & \textbf{0.609} & 0.448 \\
Graph WaveNet          & graph   & 0.363 & 0.390 & 0.450 & 0.486 & 0.422 \\
LSTM                   & rec     & 0.379 & 0.355 & 0.327 & 0.566 & 0.407 \\
DCRNN                  & graph   & 0.301 & 0.298 & 0.341 & 0.403 & 0.336 \\
GAT                    & graph   & 0.351 & 0.290 & 0.242 & 0.347 & 0.308 \\
\bottomrule
\end{tabular}}
\end{table}

\section{Discussion and Conclusion}
Our results are not a leaderboard claim; read together, they make a perspective
argument. The learned baselines do not fail because they are weak models; they are
run outside the observation-conditioned regime they were designed for, and the
operational task does not supply the recent-observation signal that regime
assumes. A tuning-free probe that instead imitates the analyst (calendar-analogous
case selection over geometric abstractions) recovers the analyst's quality in
exactly the long-horizon, observation-free regime the standard setup ignores,
while remaining auditable and cheap to stand up on a new corridor without
retraining. The lesson is about \emph{problem framing}, not model capacity: if the
forecasts operators can act on are long-horizon and observation-free, a benchmark
that always supplies recent observations may miss what matters most, and
congestion forecasting is worth evaluating on \emph{actionability}---whether a
forecast covers and correctly characterizes the major congestion operators act
on---alongside point accuracy. More broadly, our results point to the potential of
an LLM as a reasoning engine for analyst-style prediction, not merely a text
front-end.

Several limitations bound the work. Our account of the workflow comes from a single
operator (NEXCO East Japan); the deep-learning baselines are trained and tested
per corridor and receive only historical grids, without the calendar-analogous
selection and corridor priors the system uses, so the comparison probes the
observation-free regime rather than equalizing information; we evaluate a single
held-out year (2025) on holiday periods; and LLM geometric reasoning has known
boundaries that our verification mitigates but does not remove. As the inference
model is closed and NEXCO's forecasts are public, a replay-the-published-forecast
control and run-to-run variance would further rule out memorization, which we leave
to future work. We offer the system
not as a finished solution but as an existence proof that this observation-free,
analyst-style regime is real and tractable. Future work includes multi-corridor
and multi-year validation, automatic year selection, and actionability-aware
evaluation.

\begin{acks}
The authors thank NEXCO East Japan for providing the Kan-Etsu and Tohoku
Expressway congestion data used in this study, and the traffic analysts who
collaborated with us throughout the formative study.
\end{acks}



\begin{thebibliography}{20}

\bibitem{b3} V. Varghese, M. Chikaraishi, and J. Urata, ``Deep learning in transport studies: A meta-analysis on the prediction accuracy,'' \textit{J. Big Data Analytics in Transportation}, vol.~2, no.~3, pp.~199--220, 2020.
\bibitem{b6} M. J. Lighthill and G. B. Whitham, ``On kinematic waves II. A theory of traffic flow on long crowded roads,'' \textit{Proc. R. Soc. Lond. A}, vol.~229, no.~1178, pp.~317--345, 1955.
\bibitem{lstm} X. Ma, Z. Tao, Y. Wang, H. Yu, and Y. Wang, ``Long short-term memory neural network for traffic speed prediction using remote microwave sensor data,'' \textit{Transp. Res. Part C}, vol.~54, pp.~187--197, 2015.
\bibitem{dcrnn} Y. Li, R. Yu, C. Shahabi, and Y. Liu, ``Diffusion convolutional recurrent neural network: Data-driven traffic forecasting,'' in \textit{Proc. ICLR}, 2018.
\bibitem{gat} P. Veli\v{c}kovi\'{c}, G. Cucurull, A. Casanova, A. Romero, P. Li\`{o}, and Y. Bengio, ``Graph attention networks,'' in \textit{Proc. ICLR}, 2018.
\bibitem{gwn} Z. Wu, S. Pan, G. Long, J. Jiang, and C. Zhang, ``Graph WaveNet for deep spatial-temporal graph modeling,'' in \textit{Proc. IJCAI}, 2019.
\bibitem{transformer} A. Vaswani \textit{et al.}, ``Attention is all you need,'' in \textit{NeurIPS}, vol.~30, 2017.
\bibitem{cot} J. Wei \textit{et al.}, ``Chain-of-thought prompting elicits reasoning in large language models,'' in \textit{NeurIPS}, vol.~35, pp.~24824--24837, 2022.
\bibitem{b21} S. Mouselinos, H. Michalewski, and M. Malinowski, ``Beyond lines and circles: Unveiling the geometric reasoning gap in large language models,'' \textit{arXiv:2402.03877}, 2024.
\bibitem{b22} X. Wang, Y. Wang, W. Zhu, and R. Wang, ``Do large language models truly understand geometric structures?'' \textit{arXiv:2501.13773}, 2025.
\bibitem{informer} H. Zhou \textit{et al.}, ``Informer: Beyond efficient transformer for long sequence time-series forecasting,'' in \textit{Proc. AAAI}, 2021.
\bibitem{zheng2025} X. Zheng, S. A. Bagloee, and M. Sarvi, ``A comparative study of deep learning and ensemble learning to extend the horizon of traffic forecasting,'' \textit{arXiv:2504.21358}, 2025.
\bibitem{xxltraffic} D. Yin, H. Xue, A. Prabowo, S. Ao, and F. Salim, ``XXLTraffic: Expanding and extremely long traffic forecasting beyond test adaptation,'' in \textit{Proc. ACM SIGSPATIAL}, 2025.
\bibitem{causalgrit} S. Liu, J. Ying, and F. Bai, ``CausalGRIT: Causal graph reasoning for traffic congestion prediction---from statistical association to causal intervention,'' in \textit{Proc. ACM SIGSPATIAL}, 2025.
\bibitem{kosugi2022} Y. Kosugi, I. Matsunaga, H. Ge, T. Michikata, and N. Koshizuka, ``Traffic congestion prediction using toll and route search log data,'' in \textit{Proc. IEEE Int. Conf. Big Data (Big Data)}, 2022, pp.~5971--5978.
\bibitem{matsunaga2023} I. Matsunaga, Y. Kosugi, H. Ge, T. Michikata, and N. Koshizuka, ``Improving long-term traffic prediction with online search log data,'' in \textit{Proc. IEEE 47th Annu. Computers, Software, and Applications Conf. (COMPSAC)}, 2023, pp.~1750--1755.
\bibitem{frtp} H. Ge, X. Yang, I. Matsunaga, D. Huang, and N. Koshizuka, ``FRTP: Federating route search records to enhance long-term traffic prediction,'' in \textit{Proc. IEEE Int. Conf. Big Data (BigData)}, 2024, pp.~6842--6849.
\bibitem{staeformer} H. Liu, Z. Dong, R. Jiang, J. Deng, J. Deng, Q. Chen, and X. Song, ``STAEformer: Spatio-temporal adaptive embedding makes vanilla transformer SOTA for traffic forecasting,'' in \textit{Proc. ACM CIKM}, 2023.
\bibitem{urbangpt} Z. Li \textit{et al.}, ``UrbanGPT: Spatio-temporal large language models,'' in \textit{Proc. ACM SIGKDD}, 2024.
\bibitem{stllm} C. Liu \textit{et al.}, ``Spatial-temporal large language model for traffic prediction,'' in \textit{Proc. IEEE MDM}, 2024.
\bibitem{promptmining} H. Xue, T. Tang, A. Payani, and F. D. Salim, ``Prompt mining for language models-based mobility flow forecasting,'' in \textit{Proc. ACM SIGSPATIAL}, 2024.
\bibitem{geopandasai} G. Merten, G. Dejaegere, and M. Sakr, ``GeoPandas-AI: A smart class bringing LLM as stateful AI code assistant,'' in \textit{Proc. ACM SIGSPATIAL}, 2025.
\bibitem{nexco_forecaster} NEXCO East Japan, ``Jutai yoho-shi (congestion forecaster),'' Drivers' site (Doraplaza). [Online]. Available: \url{https://www.driveplaza.com/trip/column/jutaiyohoshi/}
\bibitem{nexco_guide} NEXCO East Japan, ``Congestion forecast guide,'' Doraplaza. [Online]. Available: \url{https://www.driveplaza.com/special/congest_prediction/}

\end{thebibliography}
\end{document}